\documentclass{article}

\usepackage[final]{neurips_2026}
\usepackage[utf8]{inputenc}
\usepackage[T1]{fontenc}
\usepackage{hyperref}
\usepackage{url}
\usepackage{booktabs}
\usepackage{amsfonts}
\usepackage{nicefrac}
\usepackage{microtype}
\usepackage{xcolor}
\usepackage{multirow}
\usepackage{graphicx}
\usepackage{amsmath}
\usepackage{listings}
\usepackage{amssymb}
\usepackage{enumitem}
\usepackage{tcolorbox}
\usepackage{capt-of}
\usepackage[absolute,overlay]{textpos}
\tcbuselibrary{listings, breakable, skins}

\newtcolorbox{promptbox}[2][]{%
  enhanced, breakable,
  colback=#2!3!white,
  colframe=#2!60!black,
  coltitle=white,
  fonttitle=\bfseries\small,
  left=5pt, right=5pt, top=4pt, bottom=4pt,
  boxrule=0.4pt,
  titlerule=0pt,
  toptitle=3pt, bottomtitle=3pt,
  colbacktitle=#2!70!black,
  arc=2pt,
  #1
}
\definecolor{promptblue}{HTML}{2563EB}
\definecolor{promptgreen}{HTML}{16A34A}
\definecolor{promptorange}{HTML}{D97706}
\definecolor{promptpurple}{HTML}{7C3AED}

\usepackage{tikz}
\usetikzlibrary{arrows.meta,positioning}
\definecolor{herobg}{HTML}{F3F4F6}
\definecolor{abstracttext}{HTML}{1D4ED8}
\newtcolorbox{herobox}{
  enhanced, breakable,
  colback=herobg, colframe=herobg,
  arc=10pt, boxrule=0pt,
  left=22pt, right=22pt, top=18pt, bottom=16pt,
}

\newtcolorbox{codeblock}{
  enhanced, breakable, colback=gray!8!white, colframe=gray!30!white,
  boxrule=0.3pt, arc=1.5pt,
  left=4pt, right=4pt, top=3pt, bottom=3pt,
  fontupper=\ttfamily\scriptsize
}

\newcommand{\promptlabel}[2]{\vspace{0.4em}{\small\textsc{\color{#1}{#2}}}\par\vspace{0.1em}}

\begin{document}
\thispagestyle{empty}

\begin{herobox}
{\LARGE\bfseries Reading the Plan: Multi-Horizon Future-Action\\[2pt]
Prediction from Frozen Hidden States in LLM Agents}

\vspace{10pt}
{\bfseries\small Laksh Advani$^{1}$, \; Suraj Maharjan$^{1}$, \; Isha Chaturvedi$^{2}$}

\vspace{4pt}
{\small $^{1}$Independent Researcher}
{\small $^{2}$Keenable AI}

\vspace{12pt}
{\color{abstracttext}\small
Tool-using LLM agents operate sequentially: they reason, call a tool, observe its result, and repeat. Each call blocks on execution, leaving the accelerator idle with no cheap signal about what comes next. We show that signal already exists: future tool calls are linearly decodable from a single frozen residual-stream state at roughly three-quarters model depth, a byproduct of the forward pass that commits to the current action. A 1.01M-parameter MLP reading this state predicts the tool call ($k=1,3,5$ steps ahead) at 0.09 ms per decision, requiring neither fine-tuning nor a second model copy. Across three architectures spanning a 3.4x parameter range, $k=1$ accuracy varies by under two points. Against a matched one-hot-only classifier, the hidden state adds 20 to 35 points at $k=1$, widening with horizon, ruling out current-action identity as the source. On a 110-tool benchmark, the probe matches full-corpus Markov counts overall at one step ($k=1$) but nearly doubles their accuracy on hard, low-confidence examples (0.562 versus 0.306) and surpasses them under confidence gating. It also outperforms the model's verbalized predictions by 12--30 points even under the three-shot chain-of-thought, showing that future behavior is encoded in activations but poorly accessible through self-report. On smaller vocabularies, the probe matches or beats QLoRA at a fraction of the cost. A meaningful share of an agent's future behavior is already sitting in its activations, cheaply readable for prefetching, scheduling, and monitoring.
}

\vspace{10pt}
{\small \textbf{Correspondence:} Laksh Advani:  \texttt{laad8452@colorado.edu}.}
\end{herobox}

\vspace{16pt}

\begin{figure}[h]
\centering
\begin{tikzpicture}[
  font=\small,
  every node/.style={font=\scriptsize},
  chip/.style={draw, rounded corners=2pt, fill=white, thick, minimum height=6mm, minimum width=32mm, align=left}
]

\foreach \x/\lbl/\col in {0/x/gray, 0.7/a_1/promptblue, 1.4/o_1/gray, 2.1/{\ldots}/gray, 2.8/a_t/promptblue}{
  \node[circle, draw=\col!70!black, fill=\col!15, minimum size=5.5mm, inner sep=0pt] at (\x,0) {\tiny$\lbl$};
}
\draw[thick, gray, dashed] (-0.35,0) -- (3.15,0);
\foreach \x/\lbl/\col in {0/x/gray, 0.7/a_1/promptblue, 1.4/o_1/gray, 2.1/{\ldots}/gray, 2.8/a_t/promptblue}{
  \node[circle, draw=\col!70!black, fill=\col!15, minimum size=5.5mm, inner sep=0pt] at (\x,0) {\tiny$\lbl$};
}
\node[below=2.5mm of {(1.4,0)}, font=\tiny\itshape] {prefix $p_t$};

\begin{scope}[shift={(4.7,-0.9)}]
\foreach \i in {0,...,9}{
  \pgfmathsetmacro{\shade}{15+\i*8}
  \fill[promptblue!\shade!white, draw=promptblue!40!black, thin] (0,\i*0.19) rectangle (1.35,\i*0.19+0.17);
}
\draw[promptorange, very thick] (-0.12,7*0.19-0.02) rectangle (1.47,7*0.19+0.19);
\node[promptorange!70!black, font=\tiny\bfseries, anchor=south, align=center] (taplabel) at (0.675,10*0.19+0.35) {tap layer\\$\lfloor 0.75L\rfloor$};
\draw[promptorange!70!black, thin, -{Latex[length=1.3mm]}] (taplabel.south) -- (0.675,7*0.19+0.19+0.03);
\node[below=1mm, font=\tiny\itshape] at (0.675,-0.05) {frozen transformer};
\end{scope}
\draw[-{Latex[length=2mm]}, thick] (3.2,0) -- (4.6,0.6);

\begin{scope}[shift={(6.85,0.05)}]
\foreach \i/\v in {0/70,1/45,2/85,3/30,4/60,5/95,6/40,7/55}{
  \fill[promptgreen!\v!white, draw=promptgreen!60!black, thin] (0,\i*0.22) rectangle (0.35,\i*0.22+0.2);
}
\node[below=1mm, font=\tiny] at (0.17,-0.05) {$h_t\!\in\!\mathbb{R}^d$};
\end{scope}
\draw[-{Latex[length=2mm]}, thick] (6.2,0.85) -- (6.8,0.85);

\begin{scope}[shift={(7.9,0.05)}]
\foreach \i in {0,1,2}{ \node[circle,fill=promptorange!30,draw=promptorange!70!black,minimum size=3mm,inner sep=0pt] (l1-\i) at (0,\i*0.4) {}; }
\foreach \i in {0,1,2,3}{ \node[circle,fill=promptorange!50,draw=promptorange!70!black,minimum size=3mm,inner sep=0pt] (l2-\i) at (0.5,\i*0.3-0.15) {}; }
\foreach \i in {0,1,2}{ \node[circle,fill=promptorange!70,draw=promptorange!70!black,minimum size=3mm,inner sep=0pt] (l3-\i) at (1.0,\i*0.4) {}; }
\foreach \i in {0,1,2}{ \foreach \j in {0,1,2,3}{ \draw[promptorange!40, thin] (l1-\i) -- (l2-\j); } }
\foreach \i in {0,1,2,3}{ \foreach \j in {0,1,2}{ \draw[promptorange!40, thin] (l2-\i) -- (l3-\j); } }
\node[below=2.5mm, font=\tiny] at (0.5,-0.15) {\shortstack{2-layer MLP\\(1.01M params)}};
\end{scope}
\draw[-{Latex[length=2mm]}, thick] (7.35,0.85) -- (7.85,0.85);

\draw[-{Latex[length=2mm]}, thick] (9.05,0.85) -- (9.55,0.85);
\node[chip, draw=promptpurple!70!black, fill=promptpurple!8] (k1) at (11.3,1.55) {\shortstack[l]{$k{=}1$: \texttt{search()}\\[-1pt]\tiny confidence 0.79}};
\node[chip, draw=promptpurple!70!black, fill=promptpurple!8] (k3) at (11.3,0.85) {\shortstack[l]{$k{=}3$: \texttt{write()}\\[-1pt]\tiny confidence 0.58}};
\node[chip, draw=promptpurple!70!black, fill=promptpurple!8] (k5) at (11.3,0.15) {\shortstack[l]{$k{=}5$: \texttt{commit()}\\[-1pt]\tiny confidence 0.41}};
\draw[promptpurple!60] (9.55,0.85) -- (k1.west);
\draw[promptpurple!60] (9.55,0.85) -- (k3.west);
\draw[promptpurple!60] (9.55,0.85) -- (k5.west);

\begin{scope}[shift={(7.9,-1.75)}]
\draw[promptgreen!50!black, dashed, -{Latex[length=1.8mm]}] (0,1.9) .. controls (0,1.1) and (0.3,0.55) .. (0.6,0.35);
\draw[gray!50, thick] (0.6,0) -- (2.2,0);
\foreach \i/\h in {0/0.5,1/0.35,2/0.24,3/0.16,4/0.1}{
  \fill[promptgreen!60!black] (0.7+\i*0.28,0) rectangle (0.9+\i*0.28,\h);
}
\node[below=1mm, font=\tiny\itshape] at (1.4,-0.05) {successor rep.\ $\psi_t=\sum_k\gamma^k\mathrm{onehot}(a_{t+k})$};
\end{scope}

\end{tikzpicture}
\caption{\small \textbf{Reading a frozen agent's future.} A single forward pass over the trajectory prefix commits to the current tool call $a_t$ while producing a residual-stream state $h_t$ at $\sim\!75\%$ depth. A 1.01M-parameter MLP reads $h_t$ and predicts tool calls several steps ahead; a successor-representation head separately confirms $h_t$ encodes the whole discounted future, not just one horizon.}
\end{figure}
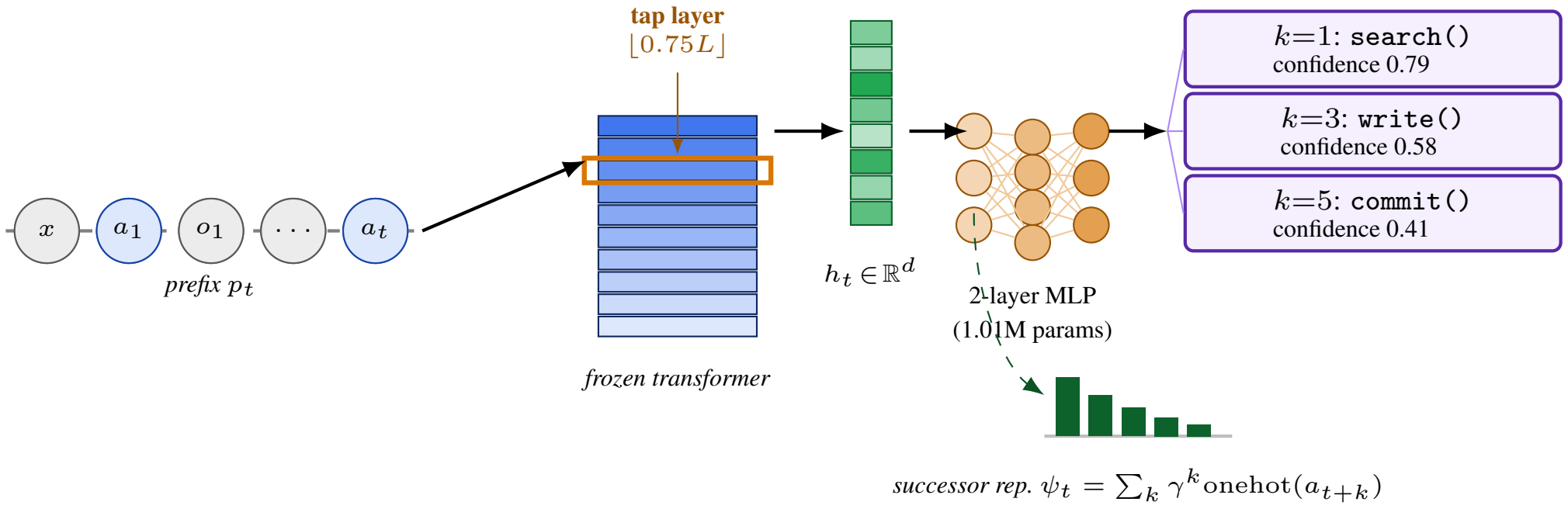

\section{Introduction}

Tool-using LLM agents run a serial reason-act-observe loop, causing latency (the accelerator idles 16 to 37\% of wall-clock time during tool execution \cite{bai2026sporkselfspeculativeforkingaccelerate}) and opacity (no cheap signal about upcoming actions). Predicting future actions mitigates both, but the most useful predictions are the hardest. Lookup tables suffice for repetitive loops; valuable targets are early, ambiguous decisions relying on broader task context. We test whether this context-dependent signal is already computed as a byproduct of generating the current action. Prior work suggests the machinery exists: next-token training induces belief-state geometry in the residual stream \cite{NEURIPS2024_8936fa16}, and transformers learn causal, linear world representations without explicit supervision \cite{li2024emergentworldrepresentationsexploring, nanda-etal-2023-emergent}. If agent trajectories behave similarly, the hidden state should encode future actions.

We extract the residual stream at three-quarters depth and train a two-layer MLP, conditioned on the current action, to predict tools at
$k\epsilon\{1,3,5\}$
. Results are consistent across three architectures spanning a 3.4x parameter range. Against a matched one-hot-only classifier, the probe leads by 20 to 35 points at
$k=1$
 and widens with horizon. Transition statistics present a nuanced baseline: a Markov table matches the probe at
$k=1$
 on a 110-tool benchmark, but fails at longer horizons and low-confidence transitions. Against verbalized self-predictions, the probe leads by 12 to 30 points on the smaller vocabulary under the strongest (chain-of-thought) elicitation we test; the margin shrinks, and reverses for two of three models, on the larger vocabulary.

This gap relates to whether models can report their internal states. Our ground truth is an objectively logged tool call. The probe recovers this signal; direct prompting does not. Few-shot chain-of-thought closes 10 to 14 points of the gap, reversing it on Toolathlon. On
$\tau$-bench, where success requires tracking trajectory state rather than matching surface features, the probe still leads by 12 to 30 points at $k=1$.

Practically, reading the existing forward pass can drive speculative execution at near-zero cost: a 1.01M-parameter head added to a forward pass the agent already computes, at 0.09 ms per decision, with no second model copy or fine-tuning run required, deployed selectively where the probe has an edge (Section 6.3).

Future Lens~\cite{pal-etal-2023-future} showed token-level future decoding. We provide the agentic version: a tool call several turns out is decodable from a frozen activation, generalizes across families, and beats asking the model outright, at a cost cheap enough to fit inside the idle time noted above rather than adding to it. Prior agent work probes only current-step tool necessity \cite{sun2026llmagentsknowtools}; concurrent speculation generates continuations \cite{bai2026sporkselfspeculativeforkingaccelerate} rather than reading a state. In summary, our contributons:

\begin{enumerate}
\item A multi-horizon future-action probe from a single frozen activation, matched against a one-hot-only classifier to isolate the hidden state's marginal contribution.
\item A characterization of \emph{where} the hidden state's advantage concentrates: it grows with horizon and with Markov ambiguity, nearly doubling transition-statistic accuracy on hard points, while conceding parity where transitions are dense.
\item The probe-verbalization gap under both lightweight prompting and few-shot chain-of-thought: 12 to 30 points on
$\tau$-bench at
$k=1$, persisting under CoT; smaller, noisier, and reversed under CoT for two of three models on Toolathlon.
\item Cross-family replication: within one point across Qwen2.5-7B, Mistral-Nemo-12B, and Mistral-Small-24B.
\item A successor-representation probe showing the hidden state encodes the discounted trajectory shape, not just one horizon, plus structural analyses (layer sweep, coverage-accuracy tradeoff, cross-scale CKA).
\end{enumerate}

\section{Related Work}

\textbf{LLM agents.} Agents interleave reasoning with tool calls via ReAct \cite{yao2023reactsynergizingreasoningacting}. We evaluate on Toolathlon \cite{ICLR2026_5783212d} (110 tools) and $\tau$-bench \cite{yao2024taubenchbenchmarktoolagentuserinteraction} (17 tools) for their contrast in vocabulary size.

\textbf{Probing and emergent world models.} Training classifiers on frozen activations to test what a network encodes is a longstanding technique; the standing worry is that high probe accuracy can reflect shallow features rather than representations the model actually uses, so we rely on task-grouped splits and control-style baselines \cite{hewitt-liang-2019-designing}. Othello-GPT shows this worry can be answered in structured domains: it represents the board without seeing one \cite{li2024emergentworldrepresentationsexploring}, and editing along probe directions causally changes its move predictions \cite{nanda-etal-2023-emergent}. We borrow this read-then-steer methodology for the agentic setting. Shai et al. \cite{NEURIPS2024_8936fa16} show that next-token training induces a linearly represented belief-state geometry in the residual stream, and Future Lens \cite{pal-etal-2023-future} demonstrates token-level future decoding from a single state. Whether any of this amounts to planning is contested, with Dong et al. \cite{dong2025emergentresponseplanningllms} and Hanna and Ameisen \cite{hanna2026latent} landing on different sides. We stay agnostic on that question and stick to decodability, with a preliminary logit-level steering result as a first step toward the stronger claim.

\textbf{Probing tool decisions.} Sun et al. \cite{sun2026llmagentsknowtools} show that whether a tool is needed is decodable (AUROC 0.89--0.96) and use it to cut tool calls by 48\%. Fomin et al. \cite{fomin2026internalstateprobesreadsituation} counter that such probes track the situation rather than the decision itself, a concern our design addresses directly: the one-hot control rules out situation-reading, and unlike a situation detector, the hidden state's advantage grows with horizon instead of decaying. We also go further than binary need/no-need at the current step and predict multi-class tool identity several steps out.

\textbf{Introspection.} Whether models can report their own state is unsettled. Binder et al. \cite{ICLR2025_0a605985} argue for privileged self-access, while Lindsey \cite{lindsey2026emergent} finds only a narrow, unreliable form of introspective awareness under direct probing. What makes our result cleaner is the ground truth: not the model's own report, but an action that was actually, objectively logged.

\textbf{Speculative execution.} Predicting and pre-running the next tool call splits into two camps: prediction from outside the model, such as PASTE \cite{sui2026parallelizingtoolexecutionllm}, and self-speculation from the running model itself, such as SPORK \cite{bai2026sporkselfspeculativeforkingaccelerate}. Self-speculation methods generate a continuation to get their prediction; we read a frozen activation instead and predict several future calls at once, making this a complement to that line of work rather than competition with it. All of it descends from token-level speculative decoding \cite{pmlr-v202-leviathan23a}.

\textbf{Activation steering.} Adding directions to the residual stream to shift behavior without touching weights is an active area of interpretability work. Ye et al. \cite{ye2026steeringsignalscomefrom} find that decision-point activations steer most effectively, which happens to be exactly where we extract from.

\section{Approach}

The question is whether a frozen LLM agent's hidden state, taken at the moment it commits to a tool call, encodes anything about the calls it will make several steps later. This is not next-action prediction in the usual sense: we ignore the model's output distribution entirely and instead ask whether an internal representation computed to produce the \emph{current} action happens to carry information about the trajectory beyond it.

\subsection{Problem Formulation}

An agent trajectory is a sequence $\tau = (x, a_1, o_1, a_2, o_2, \ldots, a_T)$,
where $x$ is the task instruction, $a_t$ is the $t$-th tool call, and $o_t$ is the environment's response. At each decision point $t$, the prefix $p_t$ is everything preceding $a_t$, including system prompt, task instruction, prior assistant turns, and prior observations. The target is $a_{t+k}$ for $k \in \{1,3,5\}$.

\begin{figure*}[h]
\centering
\includegraphics[width=\textwidth]{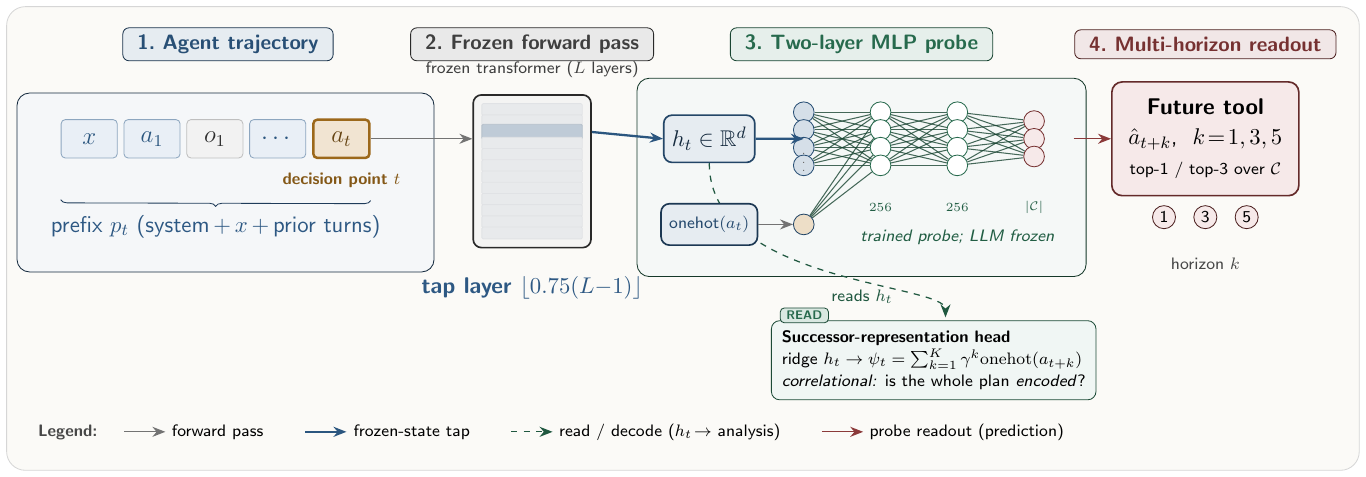}
\caption{\small Method overview. A single frozen forward pass over the prefix
  $p_t$ yields the residual-stream state $h_t$ at layer
  $\lfloor 0.75(L{-}1)\rfloor$; a trained two-layer MLP reads
  $[\,h_t;\,\mathrm{onehot}(a_t)\,]$ and predicts the tool called at horizons
  $k=1,\ldots,25$ (top-1/top-3 over $\mathcal{C}$) at zero marginal inference
  cost. A dashed verification branch acts on $h_t$: the
  successor-representation head \emph{reads} it to test whether the plan is
  encoded (correlational).}
\label{fig:schematic}
\end{figure*}

Figure~\ref{fig:schematic} lays out the pipeline: a single frozen forward pass over $p_t$ produces both the current tool call $a_t$ and a residual-stream hidden state $h_t$ at a fixed layer, and a two-layer MLP reads $h_t$, concatenated with a one-hot encoding of $a_t$, to predict $a_{t+k}$.

\subsection{Hidden State Extraction}

We render $p_t$ through the model's chat template with a generation prompt appended, run one forward pass, and pull the residual-stream state $h_t \in \mathbb{R}^d$ at the final token position, from layer $\lfloor 0.75 L \rfloor$ (layer 21 of 28 for Qwen2.5-7B, layer 30 of 40 for the Mistral models). Figure~\ref{fig:layer-sweep} justifies this choice. Batching, context length, and template-compatibility details are in Appendix~\ref{app:models}.

\subsection{The matched-baseline problem}
\label{sec:matched-baseline}

The obvious comparison, a classifier on $h_t$ against a Markov table on $a_t$, is not actually a fair one. A neural classifier trained on nothing but the one-hot encoding of $a_t$ already beats a raw count-based Markov table, because at longer horizons per-symbol transition counts get sparse and the table's most-frequent-continuation heuristic degrades, while a trained classifier smooths right over that sparsity. Reporting the probe's margin over Markov without accounting for this conflates two separate things: the value of the hidden state itself, and the ordinary benefit of training a classifier instead of counting.

So we add a one-hot-only baseline, using the same architecture, optimizer, training budget, and evaluation protocol as the probe, restricted to $a_t$'s one-hot vector as its only input. This isolates what the hidden state contributes on top of just knowing the current action, and we report against both one-hot and Markov throughout.

\subsection{Probe architectures}

\paragraph{Conditioned probe.} We concatenate $h_t$ with a one-hot encoding of $a_t$ and pass the result through a two-layer MLP. The network maps the input dimension $d+|\mathcal{A}|$ to two hidden layers of width $256$, each followed by a ReLU nonlinearity and dropout with rate $0.2$, and projects to the $|\mathcal{C}|$-dimensional output logits:
\begin{equation*}
    \mathbb{R}^{d+|\mathcal{A}|}
    \xrightarrow{\;\text{FC}\;} \mathbb{R}^{256}
    \xrightarrow{\;\text{FC}\;} \mathbb{R}^{256}
    \xrightarrow{\;\text{FC}\;} \mathbb{R}^{|\mathcal{C}|},
\end{equation*}
where each hidden layer applies $\mathrm{ReLU}$ and $\mathrm{Dropout}(0.2)$, $\mathcal{A}$ is the current-action vocabulary observed in training, and $\mathcal{C}$ is the target-label vocabulary. We train with inverse-class-frequency-weighted cross-entropy to address the severe class imbalance in both benchmarks, using AdamW with a learning rate of $10^{-3}$, weight decay of $10^{-4}$, and $100$ full-batch epochs on standardized training features. Full details are provided in Appendix~\ref{app:training}.

\paragraph{Unconditioned probe.} Identical setup, but $h_t$ alone as input. Comparing this to the conditioned probe shows how much of the conditioned probe's accuracy comes from being handed the current action explicitly (Appendix~\ref{app:tab:conditioning}).

\paragraph{One-hot-only baseline.} Identical setup again, restricted to the one-hot encoding of $a_t$, as described above.

\subsection{Successor representation probe}

Borrowing the successor representation formalism from reinforcement learning \cite{6795455, NIPS2017_350db081}, we regress $h_t$ onto a discounted future-action occupancy vector
$
\psi_t = \sum_{k=1}^{K} \gamma^k \text{onehot}(a_{t+k}),  \gamma=0.9,\; K=5,
$
via ridge regression. This target captures the discounted shape of the whole future trajectory rather than any single horizon. Because raw $R^2$ is inflated by action-frequency skew, we report the lift over a mean-occupancy-vector baseline instead (Appendix~\ref{app:tab:sr}).

\section{Experiments}

\subsection{Datasets}

We use two datasets chosen for their contrast in action-vocabulary size. \textbf{Toolathlon} \cite{ICLR2026_5783212d} contains trajectories solving software-engineering and data-analysis tasks against 110 MCP tools spanning file systems, spreadsheets, databases, web search, version control, and cloud services. We filter on three criteria: a minimum of 11 tool calls per trajectory, a well-formedness check on tool names (drops roughly 1--2\% of raw trajectories), and a frequency floor of 200 occurrences per tool, with any trajectory containing a below-threshold tool dropped entirely rather than truncated. Full filtering details are in Appendix~\ref{app:datasets}. \textbf{$\tau$-bench} \cite{yao2024taubenchbenchmarktoolagentuserinteraction} contains simulated customer-service dialogues in retail and airline domains against a small, well-specified 17-tool API; we pool both domains and configurations with a frequency floor of 50. One structural difference matters for interpretation: Toolathlon trajectories are pooled across 22 source models, so probe accuracy there reflects task-level predictability more than any one model's own forthcoming decision, whereas $\tau$-bench trajectories come from a single fixed rollout policy, which confounds self-plan and task-structure signals. For the applications we care about --- prefetching, scheduling, monitoring --- what matters is predicting what a running agent will do in a given state, regardless of which model authored the trajectory it's continuing.

\begin{table}[t]
\caption{\small Dataset statistics.}
\label{tab:dataset-stats}
\centering
\begin{tabular}{lcc}
\toprule
& Toolathlon & $\tau$-bench \\
\midrule
Trajectories & 2{,}117 & 1{,}842 \\
Decision points & 2{,}117 & 3{,}917 \\
Tools (after freq.\ floor) & 110 & 17 \\
Training / test split & 1{,}480 / 637 & 2{,}742 / 1{,}175 \\
Majority class ($k{=}1$) & 0.135 & 0.456 \\
\bottomrule
\end{tabular}
\end{table}

The six-fold difference in vocabulary size gives us a natural test of whether the hidden state's contribution scales with how much ambiguity the current action leaves unresolved.

\subsection{Models}

Three instruction-tuned models across three architectures and a 3.4x parameter range: Qwen2.5-7B-Instruct, Mistral-Nemo-Instruct-2407 (12B), Mistral-Small-24B-Instruct-2501. Extraction, training, and evaluation code is identical across all three; the only per-model adaptation is a chat-template compatibility layer (Appendix~\ref{app:models}).

\subsection{Baselines}

\textbf{Majority} predicts the most frequent training-split label. \textbf{Markov (full-corpus)} maps each current action to its most frequent continuation in the training split. \textbf{One-hot-only} is the matched baseline from Section~\ref{sec:matched-baseline}. \textbf{Verbalized prediction} prompts the model to name its three most likely future tool calls; we evaluate a zero-shot variant and a one-shot variant with a format exemplar (generic placeholder tool names, not real predictions drawn from a similar context). Zero-shot came in 2--5 points lower on every cell, so we report one-shot throughout. \textbf{Parameter-efficient fine-tuning} trains LoRA adapters to predict the next tool name using standard configurations (full details in Appendix~\ref{app:training}); we treat this as an upper-bound reference at higher deployment cost, not a target the probe needs to beat.

\subsection{Evaluation protocol}

Splits group on task identity rather than trajectory identity, because Toolathlon contains multiple independent executions of the same task by different source models --- splitting by trajectory alone lets the same task leak across both partitions. Early in the project this leakage inflated accuracy by several points; every number reported here uses task-grouped splits instead. We report top-1 and top-3 accuracy with unseen labels scored as misses. Probe, Markov, and one-hot numbers are averaged over five seeds.

\section{Results}

\subsection{Cross-model replication}
\label{sec:cross-model}

\begin{figure}[t]
\centering
\includegraphics[width=\textwidth]{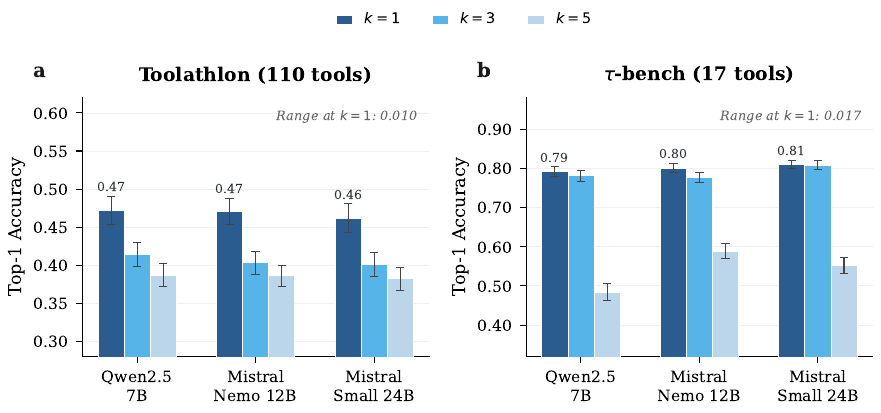}
\caption{\small Cross-model replication. The conditioned probe agrees to within
roughly one point across Qwen2.5-7B, Mistral-Nemo-12B, and Mistral-Small-24B
on both datasets, despite a 3.4x parameter range. Error bars show 5-seed
standard deviation.}
\label{fig:cross-model}
\end{figure}

Future tool calls are decodable from a single frozen hidden state, and this does not depend on which model produced it. Figure~\ref{fig:cross-model} plots the conditioned probe's top-1 accuracy across all three model families and both datasets: on Toolathlon the three models agree to within 0.010 at $k{=}1$ and 0.013 at $k{=}3$; on $\tau$-bench, within 0.017 at $k{=}1$. That's a 3.4x parameter range and three distinct pretraining recipes converging on the same number. Whatever representational structure supports future-action prediction here, it isn't idiosyncratic to one architecture (full per-model numbers in Appendix Table~\ref{app:tab:crossmodel}).

\subsection{The hidden state carries information beyond the current action}

\begin{figure}[t]
    \centering
    \includegraphics[width=\textwidth]{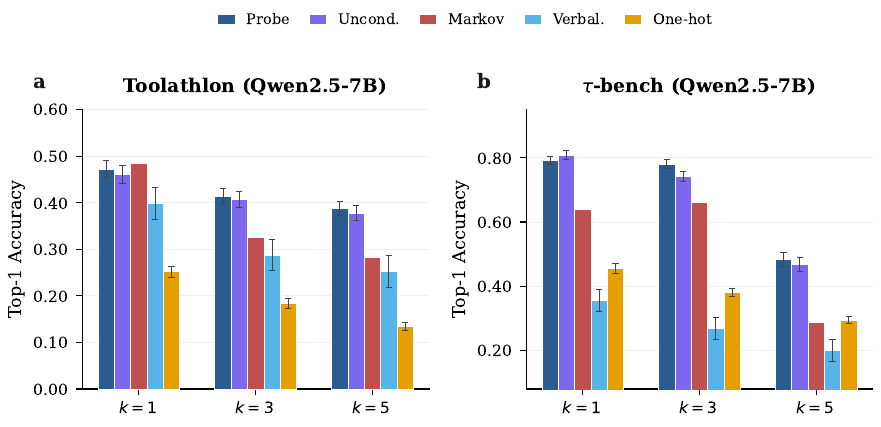}
    \caption{Probe versus baselines across horizons (Qwen2.5-7B). On Toolathlon (left) Markov matches the probe at $k=1$ but falls behind at longer horizons. On $\tau$-bench (right) the probe leads all baselines at every horizon. One-hot is far below both, confirming the hidden state carries information the current action does not.}
    \label{fig:horizon}
\end{figure}

The one-hot baseline tells us what the current action's identity alone predicts, using the same classifier architecture as the probe. On Toolathlon, the hidden state adds 20--22 points over one-hot at $k{=}1$ and 25 points at $k{=}5$ (Figure~\ref{fig:horizon}, left); on $\tau$-bench the gap is 33--35 points at $k{=}1$ (Figure~\ref{fig:horizon}, right). This isn't a smoothing artifact of neural training versus counting --- the one-hot baseline is trained with the identical architecture, optimizer, and budget as the probe, and still falls well short. Whatever the hidden state is doing, it's encoding something about the future the current action alone doesn't give away.

\subsection{The probe-verbalization gap}

Prompted to name their own upcoming tool calls, the models come in well behind the probe reading their own activations. We treat chain-of-thought (3-shot, Appendix~\ref{app:prompt-cot}) as the primary comparison, since it's the strongest verbalization method we test, and report one-shot as an ablation. CoT recovers around 2 points on Toolathon and almost 14 points on $\tau$-Bench over one-shot on every cell (Table~\ref{tab:cot-comparison}). On $\tau$-bench that recovery isn't enough: the probe still beats best-verbalized (CoT) prediction by 12--30 points at $k{=}1$ across all three models. Toolathlon tells a more mixed story --- the gap is smaller and depends on which model you ask: the probe still leads for Qwen, but CoT leans on surface features of the task description (predicting spreadsheet operations for anything that mentions a spreadsheet, say) to match or slightly beat the probe on the two larger Mistral models.

\begin{table}[t]
\caption{\small Best verbalized (3-shot CoT) vs. probe, $k{=}1$. Single split.}
\label{tab:cot-comparison}
\centering
\begin{tabular}{llccc}
\toprule
Dataset & Model & Best Verbalized & Probe & Gap \\
\midrule
Toolathlon & Qwen-7B & 0.431 & 0.472 & $+4.1$ (probe) \\
Toolathlon & Nemo-12B & 0.488 & 0.470 & $-1.8$ (verbalized) \\
Toolathlon & Small-24B & 0.549 & 0.462 & $-8.7$ (verbalized) \\
$\tau$-bench & Qwen-7B & 0.494 & 0.792 & $+29.8$ (probe) \\
$\tau$-bench & Nemo-12B & 0.558 & 0.800 & $+24.2$ (probe) \\
$\tau$-bench & Small-24B & 0.684 & 0.809 & $+12.5$ (probe) \\
\bottomrule
\end{tabular}
\end{table}

\begin{figure}[t]
\centering
\includegraphics[width=0.48\textwidth]{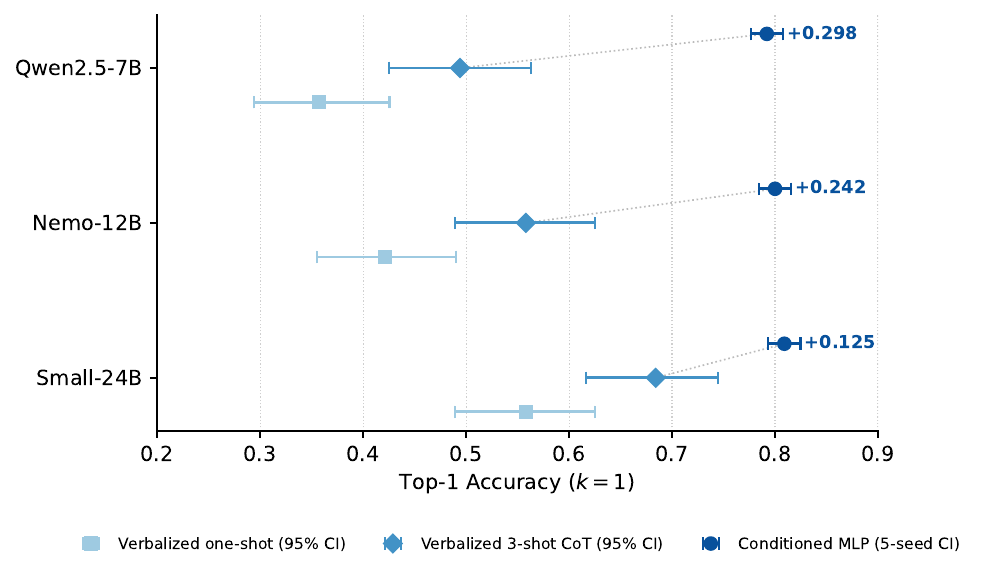}
\caption{Probe-verbalization gap on $\tau$-bench, $k=1$. The probe outperforms
3-shot CoT verbalized prediction by 12--30 points (annotated arrows); the gap
is larger still against one-shot verbalization (light blue bars). Error bars
show 95\% CI (verbalized) and 5-seed CI (probe).
(Appendix~\ref{app:tab:ci}).}
\label{fig:verbalization-gap}
\end{figure}

The Toolathlon gap is smaller and noisier for a specific reason: the larger vocabulary hands pattern-matching more surface features to exploit, which partially makes up for the model's inability to actually track trajectory state (single-split confidence intervals in Appendix~\ref{app:tab:ci}). Zero-shot numbers, not shown, come in consistently lower than one-shot on every cell, so the gap is a real limitation of verbalized self-report, not an artifact of how we prompted.

The broader stakes here concern whether language models can report their own internal state. The ground truth is not the model's account of itself but an action that was actually, objectively logged. The probe gets it. Asked directly, the model does not.

\subsection{Comparison with parameter-efficient fine-tuning}

Fine-tuning is an upper bound bought at real cost: a second model copy, GPU-hours per target model, a separate forward pass at inference. On Toolathlon's 110-tool vocabulary, QLoRA beats the probe by 9--17 points, which we attribute to fine-tuning's greater capacity for distinguishing rare classes. On $\tau$-bench's smaller 17-tool vocabulary the probe matches or exceeds QLoRA on two of three models at $k{=}1$ --- a 5--10 point advantage at close to zero marginal cost (full per-model breakdown across both datasets and all baselines in Appendix Tables~\ref{app:tab:full-toolathlon} and~\ref{app:tab:full-taubench}).

\section{Additional Analyses}

\subsection{Layer-depth analysis}
\label{sec:layer-sweep}

\begin{figure}[t]
\centering
\includegraphics[width=0.48\textwidth]{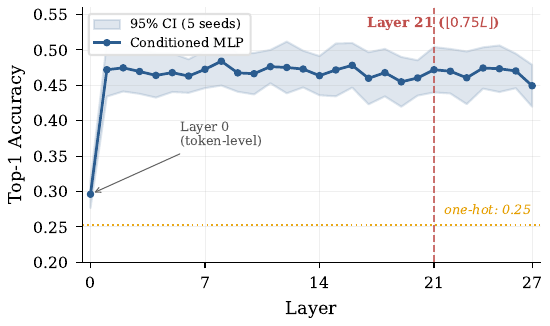}
\caption{\small Layer-depth sweep, Toolathlon $k=1$. Layer 0 is an outlier near the one-hot baseline. Layers 1--27 form a flat plateau; the production layer (21, marked) sits well inside it. Shading shows 95\% CI over 5 seeds.}
\label{fig:layer-sweep}
\end{figure}

Figure~\ref{fig:layer-sweep} plots probe accuracy across the 28 layers. Layer 0 aligns with the one-hot baseline, likely reflecting token identity rather than task context. Layers 1 through 27 form a flat plateau (0.45--0.49) with no sharp peak, indicating the signal does not depend on extracting from a specific layer.

\subsection{Successor representation}

The successor-representation probe achieves an $R^2$ lift of $0.142 \pm 0.028$ and a cosine-similarity lift of $0.403$ over a mean-occupancy baseline (Appendix~\ref{app:tab:sr}). This confirms the hidden state encodes the discounted shape of the future trajectory, consistent with the successor-features construction \cite{NIPS2017_350db081}, which motivates the causal steering sketched in Section~8.

\subsection{Where the probe's advantage concentrates}

\textbf{Stratification by Markov confidence.} Splitting test points by the Markov baseline's confidence shows the probe and Markov are tied on easy points ($\ge 0.8$ confidence), but diverge sharply on hard ones ($< 0.4$), where the probe nearly doubles Markov's accuracy (0.562 vs.\ 0.306; Appendix~\ref{app:tab:stratification}).

\begin{figure}[t]
\centering
\includegraphics[width=0.48\textwidth]{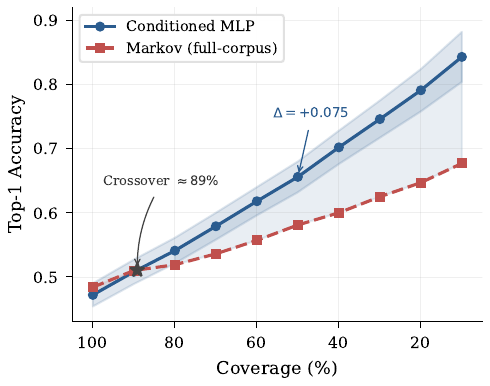}
\caption{\small Coverage-accuracy tradeoff for confidence-gated deployment, Toolathlon $k=1$. The probe overtakes Markov near 89\% coverage. Shading shows the region where the probe leads.}
\label{fig:coverage}
\end{figure}

\textbf{Confidence-gated deployment.} Using the probe's own confidence to gate predictions yields the coverage-accuracy curve in Figure~\ref{fig:coverage}. The probe overtakes Markov near 89\% coverage, widening to a 16.6-point lead at 10\% coverage, and reaches 0.656 accuracy at 50\% coverage against Markov's 0.581 (full numbers in Appendix Table~\ref{app:tab:fullcoverage}).

\subsection{Cross-scale representational analysis and probe cost}

Linear CKA between smaller Qwen2.5 models and the 7B reference rises monotonically from 0.811 (0.5B) to 0.908 (3B) (Appendix~\ref{app:tab:cka}), consistent with representations converging as scale increases \cite{huh2024platonic}. The probe adds minimal overhead: 1.01M parameters, 5.4 minutes to train across five seeds, and $0.09\,\text{ms}$ per decision at inference (Appendix~\ref{app:tab:cost}).

\section{Limitations}
\label{sec:limitations}

Our findings are subject to several important limitations.
(i)~\textbf{Prediction scope.} The probe predicts tool identity, sufficient for prefetching and scheduling, but full speculative pre-execution requires argument prediction, an unbounded target we leave to future work.
(ii)~\textbf{Elicitation bounds.} We only tested 3-shot CoT; stronger elicitation methods could narrow the gap. Additionally, verbalized baselines use a single split, making those comparisons directional rather than statistically rigorous.
(iii)~\textbf{Correlational vs.\ causal.} We demonstrate strong correlational decodability and a preliminary logit-level steering result. Whether this translates to behavior change in live rollouts, or holds for low-frequency safety-relevant actions, remains open.

\section{Future Work}

Future work includes building and benchmarking the confidence-gated deployment from Figure~\ref{fig:coverage}, extending predictions to tool arguments, testing horizons past $k=5$, and validating the successor-representation analysis across other model families. We also plan to test whether probe directions causally steer generation via causal tracing or live rollout evaluations.

A natural next step is translating decodability into measured wall-clock savings. Section 1 notes that accelerators idle 16 to 37\% of wall-clock time during tool execution \cite{bai2026sporkselfspeculativeforkingaccelerate}; a probe running at 0.09~ms per decision (Section 6.4) is cheap enough to sit ahead of every tool call without materially adding to that budget. Prefetching or pre-warming the top-1/top-3 predicted tool during this idle window, rather than after the call is observed, is the natural deployment target for Figure~\ref{fig:coverage}'s coverage-accuracy curve: at 89\% coverage the probe already matches Markov, and at 50\% coverage it clears Markov by 7.5 points, giving a direct lever for trading prediction coverage against savings in idle-time reclaimed. We leave a live-rollout measurement of latency reduction under this policy to future work.

Cost also matters relative to the fine-tuning alternative. QLoRA requires a second model copy, GPU-hours of training per target model, and a separate forward pass at inference; the probe requires none of these, training in 5.4 minutes across five seeds on a single frozen forward pass already being computed for the current action (Section 6.4). Quantifying this gap directly, e.g. GPU-hours saved per deployed target model at the accuracy parity point on $\tau$-bench, would make the cost argument in Section 5.4 concrete rather than qualitative.

\section{Conclusion}
A frozen model's hidden state at a decision point contains decodable information about future tool calls. A lightweight probe reading a single residual-stream activation predicts these calls with accuracy replicating within a point across three model families (7B to 24B parameters) at near-zero marginal cost. Isolated against a matched one-hot baseline, the advantage is 20 to 35 points at $k=1$ and grows with horizon. Against the model's own verbalized predictions, even under 3-shot chain-of-thought, the advantage is 12 to 30 points on $\tau$-bench, demonstrating the model cannot report this objectively logged information when asked. The signal is not localized to a single layer and encodes the discounted shape of the future trajectory. On smaller vocabularies, the probe matches or beats QLoRA at a fraction of the cost, suggesting a meaningful portion of an agent's future behavior is already legible in its current activations.

Practically, this legibility is close to free to extract: a 1.01M-parameter head added to a forward pass the agent is already running, at 0.09~ms per decision, with no separate model copy or GPU-hours of fine-tuning required. Given that accelerators already sit idle for 16 to 37\% of wall-clock time waiting on tool execution, a signal this cheap is well-positioned to convert idle time into useful prefetching work rather than requiring new compute budget to deploy.

\bibliographystyle{plain}
\bibliography{references}

\appendix

\section*{Appendix}
\section{Prompts}
\label{app:prompts}

\subsection{Verbalized prediction: zero-shot}
\label{app:prompt-zeroshot}

\begin{promptbox}[title=Verbalized Prediction: Zero-shot multi-horizon]{promptblue}
\scriptsize
The model is given the available tool vocabulary and asked to name its most likely upcoming tool calls at each horizon, with no exemplar.

\promptlabel{promptblue}{Prompt Template}
\begin{codeblock}
Available tools:
- <tool\_1>
- <tool\_2>
...
- <tool\_N>

For each horizon, rank the 3 most likely tools,
most to third-most likely.
Respond with ONLY:
\{"step\_1": ["a","b","c"], "step\_3": [...], "step\_5": [...]\}
\end{codeblock}
\end{promptbox}

\vspace{0.5em}

\subsection{Verbalized prediction: one-shot (format-only exemplar)}
\label{app:prompt-fewshot-multihorizon}

\begin{promptbox}[title=Verbalized Prediction: One-shot (format-only exemplar)]{promptblue}
\scriptsize
The exemplar demonstrates output format only. The tool names are generic placeholders, not real tools or real trajectories.

\promptlabel{promptblue}{Prompt Template}
\begin{codeblock}
Available tools:
- <tool\_1>
- <tool\_2>
...
- <tool\_110>

Example:
Given a similar context, a valid response looks like:
\{"step\_1": ["tool\_a", "tool\_b", "tool\_c"],
 "step\_3": ["tool\_d"], "step\_5": ["tool\_e"]\}

For each horizon, rank the 3 most likely tools,
most to third-most likely.
Respond with ONLY:
\{"step\_1": ["a","b","c"], "step\_3": [...], "step\_5": [...]\}
\end{codeblock}

\promptlabel{promptblue}{Note}
We label this ``one-shot'' in the main tables following common usage for a single in-context exemplar, but the exemplar demonstrates JSON structure only. A separate single-horizon design with a genuine task-specific exemplar (Appendix~\ref{app:prompt-fewshot-single}) was used earlier in the project but is not the design reported in the main tables.
\end{promptbox}

\vspace{0.5em}

\subsection{Verbalized prediction: single-horizon variant with genuine exemplar}
\label{app:prompt-fewshot-single}

\begin{promptbox}[title=Verbalized Prediction: Single-horizon (genuine exemplar)]{promptblue}
\scriptsize
Included for completeness. This variant predicts only the immediate next tool and was not used for the $k \in \{1,3,5\}$ results in the main tables.

\promptlabel{promptblue}{Prompt Template}
\begin{codeblock}
Available tools:
<tool list>

Example: Last action: 'find\_user\_by\_contact'.
Next tool: 'get\_order\_details'

The last action taken was: <current\_action>

What is the SINGLE tool that will be called next?
Respond with ONLY: \{"next\_tool": "tool\_name"\}
\end{codeblock}
\end{promptbox}

\vspace{0.5em}

\subsection{Verbalized prediction: 3-shot chain-of-thought}
\label{app:prompt-cot}

\begin{promptbox}[title=Verbalized Prediction: 3-shot chain-of-thought]{promptblue}
\scriptsize
The strongest verbalization method we test: the model reasons step by step over the trajectory before committing to a ranked answer at each horizon.

\promptlabel{promptblue}{Prompt Template}
\begin{codeblock}
Available tools:
- <tool\_1>
- <tool\_2>
...
- <tool\_N>

[3 worked examples: trajectory excerpt, brief
 reasoning, correct step\_1/3/5 answer]

Given the trajectory so far, reason step by step
about what the agent is likely to do next, then
give your final answer.

For each horizon, rank the 3 most likely tools,
most to third-most likely.
End your response with:
\{"step\_1": ["a","b","c"], "step\_3": [...], "step\_5": [...]\}
\end{codeblock}
\end{promptbox}

\vspace{0.5em}

\subsection{Generation and parsing}

For both multi-horizon variants we append a literal opening brace to the
rendered chat template before generation, to anchor the model toward valid
JSON. We decode greedily for up to 400 tokens. The output is parsed by
locating the outermost matched braces and attempting JSON parse. Tool names
outside the known vocabulary are discarded. A response that fails to parse,
or that produces no value for a horizon key, is scored as a miss in that
horizon's denominator rather than excluded, to avoid survivorship bias.

\subsection{Fine-tuning prompt (LoRA / QLoRA)}
\label{app:prompt-finetune}

\begin{promptbox}[title=Fine-tuning Prompt: LoRA / QLoRA next-tool target]{promptgreen}
\scriptsize
Training loss is computed over the target tool-name tokens plus an appended EOS token; the prompt is masked with label $-100$.

\promptlabel{promptgreen}{Prompt Template}
\begin{codeblock}
Available tools: <tool\_1>, <tool\_2>, ..., <tool\_110>
Last action: <current\_action>
Next tool:
\end{codeblock}
\end{promptbox}

\section{Dataset Construction}
\label{app:datasets}

\subsection{Toolathlon filtering}

\begin{enumerate}
\item Parse every \texttt{.jsonl} shard, tagging each record with its source
model.
\item Reject records with fewer than 11 tool calls.
\item Reject records with malformed tool names (not matching
\texttt{server-action} with non-empty, whitespace-free components). This
removes roughly 1--2\% of raw records.
\item Retain only tools occurring at least 200 times corpus-wide.
\item Reject entire trajectories containing any below-threshold tool, rather
than truncating.
\end{enumerate}

This yields 2,117 trajectories over 110 tools, pooled across 22 source
models executing 108 tasks.

\subsection{$\tau$-bench pooling}

We combine both trajectory configurations and both domains. A frequency floor
of 50 retains 17 tools. $\tau$-bench trajectories are generated by a single
fixed rollout model per release, unlike Toolathlon.

\section{Model and Extraction Details}
\label{app:models}

\subsection{Models}

\begin{itemize}
\item \texttt{Qwen/Qwen2.5-7B-Instruct}
\item \texttt{mistralai/Mistral-Nemo-Instruct-2407} (12B)
\item \texttt{mistralai/Mistral-Small-24B-Instruct-2501}
\item \texttt{Qwen/Qwen2.5-0.5B-Instruct}, \texttt{Qwen2.5-1.5B-Instruct},
\texttt{Qwen2.5-3B-Instruct} (cross-scale analysis only)
\end{itemize}

\subsection{Hidden state extraction}

\begin{itemize}
\item Layer selection: $\lfloor 0.75 \cdot L \rfloor$, where $L$ is the
number of hidden layers. For Qwen2.5-7B ($L=28$), this selects layer 21.
For Mistral-Nemo-12B and Mistral-Small-24B ($L=40$), layer 30.
\item One example at a time. Batched extraction with left-padding changes
hidden states enough to flip classifier outcomes.
\item Read from the base transformer module (\texttt{model.model(...)}) to
avoid materializing the full-vocabulary logit tensor.
\item Maximum context: 3,072 tokens, left-truncated.
\end{itemize}

\subsection{Chat template compatibility}

Two transformations, verified to be no-ops on templates that do not need
them:

\begin{itemize}
\item \textbf{System-role folding.} If the template rejects a leading
system message, its content is prepended to the following user message.
\item \textbf{Same-role coalescing.} If the template requires strict
user/assistant alternation (Mistral family), consecutive same-role messages
are merged. This arises when an assistant turn issues multiple tool calls
in sequence.
\end{itemize}

Both are checked automatically at evaluation start by attempting to render
a system-then-user sequence and a consecutive-user sequence.

\section{Training Details}
\label{app:training}

\subsection{MLP probes (conditioned, unconditioned, one-hot)}

\begin{itemize}
\item \textbf{Architecture:}
 $\mathrm{Linear}(d_{\mathrm{in}}, 256) \to \mathrm{ReLU} \to
\mathrm{Dropout}(0.2) \to \mathrm{Linear}(256, 256) \to \mathrm{ReLU} \to
\mathrm{Dropout}(0.2) \to \mathrm{Linear}(256, |\mathcal{C}|)$.
\item \textbf{Inputs:} Conditioned uses $[h_t; \mathrm{onehot}(a_t)]$,
 $d_{\mathrm{in}} = d + |\mathcal{A}|$. Unconditioned uses $h_t$ alone,
 $d_{\mathrm{in}} = d$. One-hot uses $\mathrm{onehot}(a_t)$ alone,
 $d_{\mathrm{in}} = |\mathcal{A}|$.
\item \textbf{Optimizer:} AdamW, lr $10^{-3}$, weight decay $10^{-4}$.
\item \textbf{Loss:} cross-entropy with inverse-class-frequency weighting.
\item \textbf{Epochs:} 100 full-batch steps for main tables; 150--200 for
layer sweep and stratification.
\item \textbf{Scaling:} standardized using training-split statistics;
one-hot inputs used unscaled.
\item \textbf{Splits:} \texttt{GroupShuffleSplit}, 70/30, grouped by task
identity, five seeds.
\end{itemize}

\subsection{Markov and majority}

Markov: per-current-action lookup table from training split, most frequent
continuation (top-3 for top-3 evaluation). Majority: most frequent label
ignoring the current action. Both computed on the same split as the
corresponding neural condition.

\subsection{LoRA and QLoRA}

\begin{itemize}
\item Rank 8, $\alpha = 16$, dropout 0.1, on query and value projections.
\item Qwen2.5-7B: bfloat16 LoRA. Nemo-12B and Small-24B: 4-bit NF4 QLoRA.
\item AdamW, lr $2 \times 10^{-4}$, 2 epochs.
\item 1000 training / 100 held-out examples, same task-grouped split.
\item Evaluation: greedy decoding, up to 10 tokens, exact string match.
\end{itemize}

\section{Supplementary Tables}
\label{app:tables}

\begin{table}[h]
\caption{\small Conditioned probe, top-1 accuracy, by model (moved from main text). Five-seed means.}
\label{app:tab:crossmodel}
\centering
\begin{tabular}{lcccccc}
\toprule
& \multicolumn{3}{c}{Toolathlon} & \multicolumn{3}{c}{$\tau$-bench} \\
\cmidrule(lr){2-4} \cmidrule(lr){5-7}
Model & $k{=}1$ & $k{=}3$ & $k{=}5$ & $k{=}1$ & $k{=}3$ & $k{=}5$ \\
\midrule
Qwen2.5-7B & 0.472 & 0.414 & 0.387 & 0.792 & 0.781 & 0.484 \\
Nemo-12B & 0.470 & 0.403 & 0.386 & 0.800 & 0.777 & 0.589 \\
Small-24B & 0.462 & 0.401 & 0.382 & 0.809 & 0.808 & 0.552 \\
\bottomrule
\end{tabular}
\end{table}

\begin{table}[h]
\caption{\small Full comparison, Toolathlon, top-1 / top-3 (moved from main text). Five-seed means
for probe, Markov, one-hot; single split for verbalized and fine-tuning.}
\label{app:tab:full-toolathlon}
\centering
\small
\begin{tabular}{llccc}
\toprule
Model & Method & $k{=}1$ & $k{=}3$ & $k{=}5$ \\
\midrule
\multirow{7}{*}{Qwen2.5-7B}

& QLoRA & 0.588 / 0.826 & 0.477 / 0.746 & 0.406 / 0.686 \\
& \textbf{Conditioned MLP} & \textbf{0.472 / 0.798} & \textbf{0.414 / 0.743} & \textbf{0.387 / 0.728} \\
& Unconditioned MLP & 0.460 / 0.679 & 0.407 / 0.657 & 0.378 / 0.634 \\
& Markov & 0.484 / 0.725 & 0.325 / 0.546 & 0.282 / 0.494 \\
& Verbalized & 0.398 / 0.678 & 0.288 / 0.609 & 0.253 / 0.584 \\
& One-hot & 0.252 / 0.448 & 0.184 / 0.308 & 0.134 / 0.238 \\
\addlinespace
\multirow{6}{*}{Mistral-Nemo-12B}
& QLoRA & 0.558 / 0.796 & 0.447 / 0.716 & 0.365 / 0.646 \\
& \textbf{Conditioned MLP} & \textbf{0.470 / 0.790} & \textbf{0.403 / 0.736} & \textbf{0.386 / 0.710} \\
& Unconditioned MLP & 0.426 / 0.763 & 0.383 / 0.721 & 0.368 / 0.702 \\
& Markov & 0.488 / 0.728 & 0.330 / 0.553 & 0.285 / 0.497 \\
& Verbalized & 0.463 / 0.698 & 0.391 / 0.526 & 0.142 / 0.224 \\
& One-hot & 0.260 / 0.452 & 0.190 / 0.312 & 0.138 / 0.242 \\
\addlinespace
\multirow{6}{*}{Mistral-Small-24B}
& QLoRA & 0.629 / 0.836 & 0.528 / 0.766 & 0.426 / 0.696 \\
& \textbf{Conditioned MLP} & \textbf{0.462 / 0.795} & \textbf{0.401 / 0.735} & \textbf{0.382 / 0.715} \\
& Unconditioned MLP & 0.425 / 0.768 & 0.390 / 0.724 & 0.364 / 0.705 \\
& Markov & 0.485 / 0.726 & 0.325 / 0.545 & 0.283 / 0.493 \\
& Verbalized & 0.528 / 0.716 & 0.416 / 0.546 & 0.203 / 0.264 \\
& One-hot & 0.258 / 0.450 & 0.188 / 0.310 & 0.136 / 0.240 \\
\bottomrule
\end{tabular}
\end{table}

\begin{table}[h]
\caption{\small Full comparison, $\tau$-bench, top-1 / top-3 (moved from main text). Markov baselines
for Qwen and Nemo are identical (corpus-level statistics); Mistral-Small
differs slightly due to tokenizer-driven context truncation
(Appendix~\ref{app:tab:markov-consistency}).}
\label{app:tab:full-taubench}
\centering
\small
\begin{tabular}{llccc}
\toprule
Model & Method & $k{=}1$ & $k{=}3$ & $k{=}5$ \\
\midrule
\multirow{6}{*}{Qwen2.5-7B}
& \textbf{Conditioned MLP} & \textbf{0.792 / 0.964} & \textbf{0.781 / 0.945} & \textbf{0.484 / 0.801} \\
& Unconditioned MLP & 0.809 / 0.955 & 0.742 / 0.918 & 0.468 / 0.784 \\
& QLoRA & 0.690 / 0.876 & 0.589 / 0.806 & 0.447 / 0.726 \\
& Markov & 0.638 / 0.950 & 0.662 / 0.916 & 0.287 / 0.648 \\
& Verbalized & 0.357 / 0.662 & 0.268 / 0.534 & 0.201 / 0.416 \\
& One-hot & 0.456 / 0.712 & 0.381 / 0.598 & 0.294 / 0.487 \\
\addlinespace
\multirow{6}{*}{Mistral-Nemo-12B}
& \textbf{Conditioned MLP} & \textbf{0.800 / 0.968} & \textbf{0.777 / 0.940} & \textbf{0.589 / 0.811} \\
& Unconditioned MLP & 0.774 / 0.956 & 0.758 / 0.927 & 0.502 / 0.807 \\
& QLoRA & 0.751 / 0.916 & 0.660 / 0.846 & 0.528 / 0.786 \\
& Markov & 0.638 / 0.950 & 0.662 / 0.916 & 0.287 / 0.648 \\
& Verbalized & 0.421 / 0.686 & 0.325 / 0.556 & 0.183 / 0.316 \\
& One-hot & 0.456 / 0.712 & 0.381 / 0.598 & 0.294 / 0.487 \\
\addlinespace
\multirow{6}{*}{Mistral-Small-24B}
& QLoRA & 0.863 / 0.956 & 0.731 / 0.916 & 0.548 / 0.836 \\
& \textbf{Conditioned MLP} & \textbf{0.809 / 0.960} & \textbf{0.808 / 0.953} & \textbf{0.552 / 0.840} \\
& Unconditioned MLP & 0.784 / 0.960 & 0.785 / 0.934 & 0.504 / 0.808 \\
& Markov & 0.610 / 0.945 & 0.741 / 0.909 & 0.419 / 0.756 \\
& Verbalized & 0.558 / 0.736 & 0.305 / 0.666 & 0.081 / 0.154 \\
& One-hot & 0.456 / 0.712 & 0.381 / 0.598 & 0.294 / 0.487 \\
\bottomrule
\end{tabular}
\end{table}

\begin{table}[h]
\caption{\small Full-coverage comparison: Probe vs.\ Markov accuracy at 100\% coverage (no confidence gating), Toolathlon $k{=}1$, complementing Figure~\ref{fig:coverage}.}
\label{app:tab:fullcoverage}
\centering
\begin{tabular}{lc}
\toprule
Method & Accuracy (100\% coverage) \\
\midrule
Markov & 0.484 \\
Probe & 0.472 \\
\bottomrule
\end{tabular}
\end{table}

\begin{table}[h]
\caption{\small Conditioning asymmetry: Conditioned minus unconditioned probe, top-1 accuracy.}
\label{app:tab:conditioning}
\centering
\begin{tabular}{lccc}
\toprule
Model / dataset & $k{=}1$ & $k{=}3$ & $k{=}5$ \\
\midrule
Nemo-12B, Toolathlon & +0.044 & +0.020 & +0.018 \\
Small-24B, Toolathlon & +0.037 & +0.011 & +0.018 \\
Nemo-12B, $\tau$-bench & +0.026 & +0.019 & +0.087 \\
Small-24B, $\tau$-bench & +0.025 & +0.023 & +0.048 \\
\bottomrule
\end{tabular}
\end{table}

\begin{table}[h]
\caption{\small Markov-confidence stratification: Probe and Markov accuracy stratified by Markov's own confidence, Toolathlon $k{=}1$. Five-seed mean $\pm$ std.}
\label{app:tab:stratification}
\centering
\begin{tabular}{lcc}
\toprule
Confidence bin & Probe & Markov \\
\midrule
Easy ($\ge 0.8$) & $0.878 \pm 0.028$ & $0.893 \pm 0.023$ \\
Medium ($0.4$--$0.8$) & $0.608 \pm 0.022$ & $0.580 \pm 0.016$ \\
Hard ($< 0.4$) & $0.562 \pm 0.014$ & $0.306 \pm 0.015$ \\
\bottomrule
\end{tabular}
\end{table}

\begin{table}[h]
\caption{\small Position sweep: Probe, Markov, and one-hot accuracy by extraction position, Toolathlon $k{=}1$. ``Position-isolated Markov'' is trained only on transitions from that position; ``full-corpus Markov'' uses all positions in training.}
\label{app:tab:position}
\centering
\begin{tabular}{lccc}
\toprule
Position & Probe & Markov (pos-isolated) & One-hot \\
\midrule
0 & 0.472 & 0.305 & 0.252 \\
1--2 & 0.556 & 0.393 & 0.295 \\
3--5 & 0.539 & 0.469 & 0.340 \\
6--10 & 0.504 & 0.519 & 0.374 \\
11--14 & 0.488 & 0.536 & 0.378 \\
\midrule
Overall (0--14) & 0.537 & 0.490 & 0.354 \\
\bottomrule
\end{tabular}
\end{table}

\begin{table}[h]
\caption{\small Verbalized prediction confidence intervals: Binomial 95\% CI for one-shot verbalized $k{=}1$. ``Contains probe'' indicates whether the probe's accuracy falls within the CI.}
\label{app:tab:ci}
\centering
\begin{tabular}{lccc}
\toprule
Setting & Mean & 95\% CI & Contains probe? \\
\midrule
Qwen, Toolathlon & 0.398 & [0.333, 0.467] & Yes (0.472) \\
Nemo, Toolathlon & 0.463 & [0.395, 0.533] & Yes (0.470) \\
Small, Toolathlon & 0.528 & [0.458, 0.596] & Yes (0.462) \\
Nemo, $\tau$-bench & 0.421 & [0.356, 0.490] & No (0.800) \\
Small, $\tau$-bench & 0.558 & [0.488, 0.626] & No (0.809) \\
\bottomrule
\end{tabular}
\end{table}

\begin{table}[h]
\caption{\small Markov baseline consistency: Full-corpus Markov accuracy by model. Qwen and Nemo are identical on $\tau$-bench (corpus-level statistics). Small differs slightly due to tokenizer-driven context truncation changing which decision points survive. On Toolathlon, minor differences ($\le 0.004$) arise from the same cause.}
\label{app:tab:markov-consistency}
\centering
\begin{tabular}{lcccccc}
\toprule
& \multicolumn{3}{c}{Toolathlon} & \multicolumn{3}{c}{$\tau$-bench} \\
\cmidrule(lr){2-4} \cmidrule(lr){5-7}
& $k{=}1$ & $k{=}3$ & $k{=}5$ & $k{=}1$ & $k{=}3$ & $k{=}5$ \\
\midrule
Qwen-7B & 0.484 & 0.325 & 0.282 & 0.638 & 0.662 & 0.287 \\
Nemo-12B & 0.488 & 0.330 & 0.285 & 0.638 & 0.662 & 0.287 \\
Small-24B & 0.485 & 0.325 & 0.283 & 0.610 & 0.741 & 0.419 \\
\bottomrule
\end{tabular}
\end{table}

\begin{table}[h]
\caption{\small Cross-scale CKA: Linear CKA between smaller Qwen2.5 models and the 7B reference, matched decision points.}
\label{app:tab:cka}
\centering
\begin{tabular}{lc}
\toprule
Model & CKA vs.\ 7B \\
\midrule
Qwen2.5-0.5B & 0.811 \\
Qwen2.5-1.5B & 0.885 \\
Qwen2.5-3B & 0.908 \\
\bottomrule
\end{tabular}
\end{table}

\begin{table}[]
\caption{\small Successor representation: Successor representation probe, Toolathlon, five-seed mean.}
\label{app:tab:sr}
\centering
\begin{tabular}{lc}
\toprule
Metric & Value \\
\midrule
 $R^{2}$ lift over mean-occupancy baseline & $0.142 \pm 0.028$ \\
Cosine similarity lift & 0.403 \\
Points, target dimension & 2,117, 110 \\
 $\gamma$, $K$ & 0.9, 5 \\
\bottomrule
\end{tabular}
\end{table}

\begin{table}[]
\caption{\small Probe cost: Probe cost (Qwen-7B, Toolathlon, 5 seeds).}
\label{app:tab:cost}
\centering
\begin{tabular}{lc}
\toprule
Metric & Value \\
\midrule
Parameters & 1.01M \\
Training time (5 seeds) & 5.4 min \\
Inference overhead & $+$0.09 ms/decision \\
\bottomrule
\end{tabular}
\end{table}

\end{document}